\documentclass[sigconf,nonacm]{aamas} 

\usepackage{balance} 
\usepackage{graphicx}
\usepackage{array}
\usepackage{placeins}
\usepackage{xcolor}
\usepackage{tikz}
\usetikzlibrary{arrows.meta,positioning}

\setcopyright{none}
\fancypagestyle{arxivstyle}{%
  \fancyhf{}%
  \fancyfoot[C]{\small\thepage}%
}

\title{Informing the Base Policy with Manipulator State for Coordinated Quadrupedal Loco-Manipulation}
\author{Siyuan Li, Qinqin Xiao, Zhiyong Lu, Xingyu Dai, Peng Liu}
\affiliation[obeypunctuation=true]{%
  \institution{Harbin Institute of Technology},~\country{China}
}
\renewcommand{\shortauthors}{Siyuan Li et al.}

\begin{abstract}
Loco-manipulation policy learning for quadrupedal manipulators is an important yet challenging problem that requires whole-body coordination. A common learning-based paradigm is hierarchical: a base policy is trained for locomotion and paired with an arm controller, on top of which a higher-level policy generates base and manipulator commands. Such a base policy tracks only its own motion command and has limited awareness of the manipulator state, which limits whole-body coordination. We propose to inform the base policy with the manipulator state from two complementary perspectives: (i) a compact five-dimensional arm-to-base message, comprising the remaining end-effector displacement, its magnitude, and the arm's manipulability, which tells the base what the arm still needs to do and how well it can do it; and (ii) a graded manipulability reward, defined relative to a fixed reference, which penalizes low-capability arm configurations and gives the base an incentive to act on this information. In command-tracking experiments, the informed base policy yields better whole-body coordination than existing methods, with substantially more accurate end-effector tracking and improved base command tracking. On the dynamic object grasping benchmark, replacing only the base policy of the state-of-the-art method DQ-Net with the informed one raises the grasp success rate of the vision-based policy by 17.68\%, averaged over four difficulty levels. Ablation studies confirm that the two components are complementary, and real-world experiments validate the effectiveness of our method.
\end{abstract}


\begin{document}
\maketitle
\hypersetup{%
  pdfauthor={Siyuan Li, Qinqin Xiao, Zhiyong Lu, Xingyu Dai, Peng Liu},
  pdfcreator={LaTeX},
  pdfkeywords={quadrupedal loco-manipulation, whole-body coordination, reinforcement learning, manipulability, dynamic object grasping}
}
\pagestyle{arxivstyle}
\thispagestyle{arxivstyle}
\raggedbottom

\section{Introduction}

Quadrupedal loco-manipulation combines the mobility of legged platforms with the dexterity of robotic arms, enabling robots to interact with dynamic environments beyond the capability of either locomotion or manipulation alone. However, achieving such versatility requires effective whole-body coordination, where the base and the arm jointly adapt their motions to satisfy manipulation objectives while maintaining locomotion stability~\cite{bellicoso2019alma,fu2022deep,sleiman2021unified}. Learning-based controllers commonly adopt a hierarchical policy architecture~\cite{liu2025visual,liang2026dqnet,wang2025quadwbg}, in which a task-level high-level policy generates commands, such as base velocities and end-effector poses, while a low-level policy executes these commands through coordinated whole-body motion control. For quadrupedal mobile manipulators, the low-level controller typically further decomposes into a base policy for locomotion and an arm controller for manipulation. Visual Whole-Body Control (VBC)~\cite{liu2025visual} follows this design: an inverse-kinematics (IK) solver serves as the arm controller, while the base policy is trained via reinforcement learning to track randomly sampled locomotion commands. The resulting low-level policy is then frozen and reused by high-level policies for various downstream tasks, including dynamic object grasping~\cite{liang2026dqnet}.

\begin{figure}[t]
    \centering
    \includegraphics[width=\columnwidth]{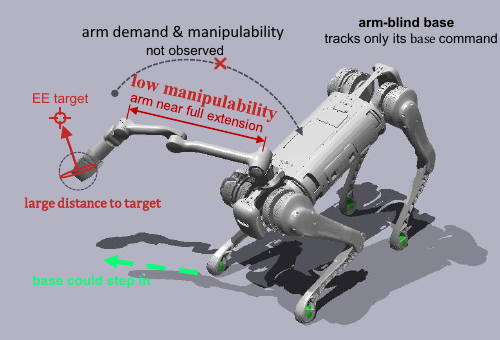}
    \caption{A failure case of whole-body coordination. Without explicit feedback on arm demand and manipulability, the base may fail to assist as the arm nears full extension, degrading end-effector tracking.}
    \Description{A quadrupedal mobile manipulator in a low-manipulability configuration fails to track the indicated end-effector target accurately.}
    \label{fig:low_manipulability_case}
\end{figure}
However, in the VBC hierarchy described above, base and arm execution remain loosely coupled~\cite{liu2025visual,liang2026dqnet}. As illustrated in Figure~\ref{fig:low_manipulability_case}, the base policy mainly observes the robot's locomotion state and tracks base-motion commands, without explicit awareness of the arm's remaining tracking demand or its current motion capability. Such awareness is crucial because the base can assist manipulation from two complementary perspectives: reducing the arm's tracking demand by moving the end effector closer to its target, and preserving arm motion capability by avoiding configurations with limited manipulability~\cite{yoshikawa1985manipulability}. Without access to these signals or an objective that encourages such behaviors, the base policy may fail to provide timely assistance when the arm approaches workspace limits or enters low-manipulability configurations, resulting in degraded end-effector tracking performance. This limitation is particularly critical for dynamic grasping~\cite{akinola2021dynamic,burgesslimerick2022dgbench}, where continuously changing targets require rapid and coordinated adaptation between base motion and arm execution.

Prior work already supplies manipulation-related information through body guidance~\cite{pan2025roboduet}, predicted arm wrenches~\cite{ma2022combining}, and tactile or force feedback~\cite{zhou2026tactile,hu2026tacloco,zhi2025unified}. Unified policies and hybrid controllers also coordinate locomotion and manipulation~\cite{fu2022deep,jiang2025omnidirectional,schperberg2026safe,yan2026projection}. Manipulability-aware optimization further incorporates arm capability into reactive motion generation~\cite{haviland2021neo,haviland2022holistic}. Collectively, these studies demonstrate several complementary routes to improving arm--base coordination. However, comparatively little attention has been paid to the modular VBC-style setting, where the base policy is trained separately and reused across tasks. In this setting, how the base should account for manipulation demand and arm capability remains underexplored.

Our key insight is that the base should observe arm demand and be rewarded for preserving arm capability. Then, we introduce \emph{Demand--Capability Policy Conditioning} (DCPC) and \emph{Graded Relative Manipulability Shaping} (GRMS). DCPC adds a five-dimensional message to the base observation history: residual end-effector displacement, its magnitude, and arm manipulability. This state feedback lets the policy learn how to assist the arm. GRMS penalizes capability degradation relative to a fixed reference, encouraging the base to avoid low-capability configurations. Together, they connect observable demand and capability with a capability-preserving objective. Method changes are confined to base-policy observations and rewards; high-level policies are retrained within the retained architecture, training procedure, and control interface.

We evaluate the proposed method from three perspectives: low-level whole-body coordination, downstream dynamic grasping, and real-world transfer. In simulated command tracking, the informed base policy achieves more accurate end-effector tracking while maintaining locomotion stability and base-motion control. For downstream evaluation, we integrate the informed base policy into the DQ-Net~\cite{liang2026dqnet} hierarchical framework with both privileged teacher and visual student policies. On the DQ-Bench dynamic-grasping benchmark~\cite{liang2026dqnet}, the proposed method improves grasping performance across different object-motion difficulties, demonstrating that enhanced low-level coordination benefits task-level manipulation. Ablation studies verify the complementary roles of DCPC and GRMS, and further analysis shows that the proposed method effectively reduces the occurrence of low-manipulability configurations. Real-world experiments on a Unitree B2 quadruped with a Z1 arm further validate the transferability of the informed base policy to hardware. Code and supplementary videos are available at the anonymous project page: \url{https://anonymous.4open.science/r/aamas_supplementary_material-1557/}. In summary, the contributions of this work are:

\begin{itemize}
    \item \textbf{DCPC}, an arm-to-base observation conditioning mechanism that provides the base policy with explicit awareness of the arm's remaining tracking demand and motion capability.
    \item \textbf{GRMS}, a reference-normalized, two-threshold manipulability shaping method that encourages the base policy to maintain arm capability without imposing hard kinematic constraints.
\end{itemize}

\section{Related Work}
\subsection{Whole-Body Coordination}
\label{sec:related_wbc}

A recent review distinguishes model-based, learned, and hybrid approaches to quadrupedal loco-manipulation~\cite{rahman2026review}. \emph{Model and hybrid control.} Predictive and whole-body controllers handle contact dynamics~\cite{neunert2018wholebody,li2025cafempc}, arm--base coordination~\cite{bellicoso2019alma,sleiman2021unified}, collision constraints~\cite{chiu2022collision}, and joint torques~\cite{molnar2026whole}. Xu et al. combine coordinated trajectory optimization with dynamically compensated, decoupled controllers~\cite{xu2025tracking}; Sambhus et al. retain non-negligible arm dynamics in nonlinear model predictive control~\cite{sambhus2026nonlinear}. Hybrid methods use wrench-conditioned locomotion~\cite{ma2022combining}, learned corrections to model-based control~\cite{cheng2025rambo}, or policy-aware predictive planning~\cite{sima2026reco}. Schperberg et al. combine admittance control, learned locomotion, and a reference governor for constraint enforcement~\cite{schperberg2026safe}. Policy Action Dynamics Projection maps learned joint commands into contact-consistent dynamics variables before whole-body optimization~\cite{yan2026projection}. Despite their different formulations, these approaches achieve coordination through an explicit mechanism that shapes whole-body actions before execution and maintains consistency with system dynamics.

\emph{Tactile and force feedback.} Learned force control regulates contact interaction~\cite{portela2024force}. Zhou et al. combine visual--tactile planning with low-level tracking of motion and tactile targets~\cite{zhou2026tactile}; TAC-LOCO feeds compact tactile latents into unified leg--arm--gripper control~\cite{hu2026tacloco}. Zhi et al. unify position and force commands using estimated external forces~\cite{zhi2025unified}. Taken together, this line of work treats physical interaction as the central signal through which whole-body behavior adapts during contact-rich tasks.

\emph{Unified policies.} Learning supports legged motor skills~\cite{hwangbo2019learning}, joint leg--arm control~\cite{fu2022deep}, cooperative policies~\cite{pan2025roboduet}, and arm-assisted stabilization~\cite{huang2024tail}. Jiang et al. use nonlinear reward fusion for omnidirectional wheeled-quadruped pose tracking~\cite{jiang2025omnidirectional}; MLM combines multi-task trajectories, curriculum sampling, and history-based prediction~\cite{liu2026mlm}. Sun et al. study shared locomotion/manipulation representations using reconfigurable limbs~\cite{sun2023reconfigurable}. Taken together, these studies frame whole-body coordination as an outcome of the coupling between locomotion and manipulation objectives.

\subsection{Quadrupedal Loco-Manipulation}
\label{sec:related_tasks}

\emph{Hierarchical architectures.} VBC places visual task policies above a frozen controller~\cite{liu2025visual}, and DQ-Net applies this hierarchy to dynamic grasping~\cite{liang2026dqnet}. UMI-on-Legs and Human2LocoMan connect demonstration-based task policies to whole-body control~\cite{ha2025umi,niu2025human2locoman}. QuadWBG guides high-level base positioning using reachability~\cite{wang2025quadwbg}, while PAKE generates partial torso--arm references in a learned kinematic latent space~\cite{he2026pake}. HCLM combines high-level cooperative trajectories with lower-level motion and interaction control for two quadrupeds~\cite{li2026hclm}. These architectures use hierarchical interfaces to translate task-level decisions into coordinated whole-body behavior. Although this separation simplifies task learning, it also places greater responsibility on the low-level controller to resolve arm--base interactions. Other systems address heavy-object handling~\cite{rigo2024hierarchical}, multi-contact interaction~\cite{sleiman2025guided}, and badminton~\cite{ma2025badminton}. Dynamic grasping uses predictive planning~\cite{allen1993automated,marturi2019dynamic,akinola2021dynamic}, visual feedback~\cite{morrison2020learning,song2020grasping,huang2023earl,xie2025gap}, motion benchmarks~\cite{burgesslimerick2022dgbench}, and reactive mobile control~\cite{burgesslimerick2023architecture}. Dynamic tasks make this translation especially demanding because both the target and robot state evolve during execution. The low-level controller must therefore convert incoming commands into achievable motion while preserving the arm--base coordination required by the high-level policy.

\subsection{Manipulability-Aware Coordination}

Manipulability and dexterity measures~\cite{yoshikawa1985manipulability,klein1987dexterity}, singularity-robust IK~\cite{nakamura1986inverse}, and constrained workspace analysis~\cite{vahrenkamp2015constrained} characterize kinematic capability. Mobile-manipulator methods extend these ideas to base--arm motion generation~\cite{bayle2003manipulability,vannoy2008ramp}, reactive optimization~\cite{haviland2021neo,haviland2022holistic}, and manipulability-ellipsoid learning and tracking~\cite{jaquier2021geometry}. Human2LocoMan rejects low-manipulability targets~\cite{niu2025human2locoman}. Such measures therefore serve not only to describe dexterity but also to guide motion away from poorly conditioned arm configurations. DCPC uses this capability information together with residual arm demand to inform the base policy, while GRMS turns capability preservation into a graded objective defined relative to a fixed reference.

\begin{figure*}[t]
\centering
\includegraphics[width=\textwidth,pagebox=cropbox]{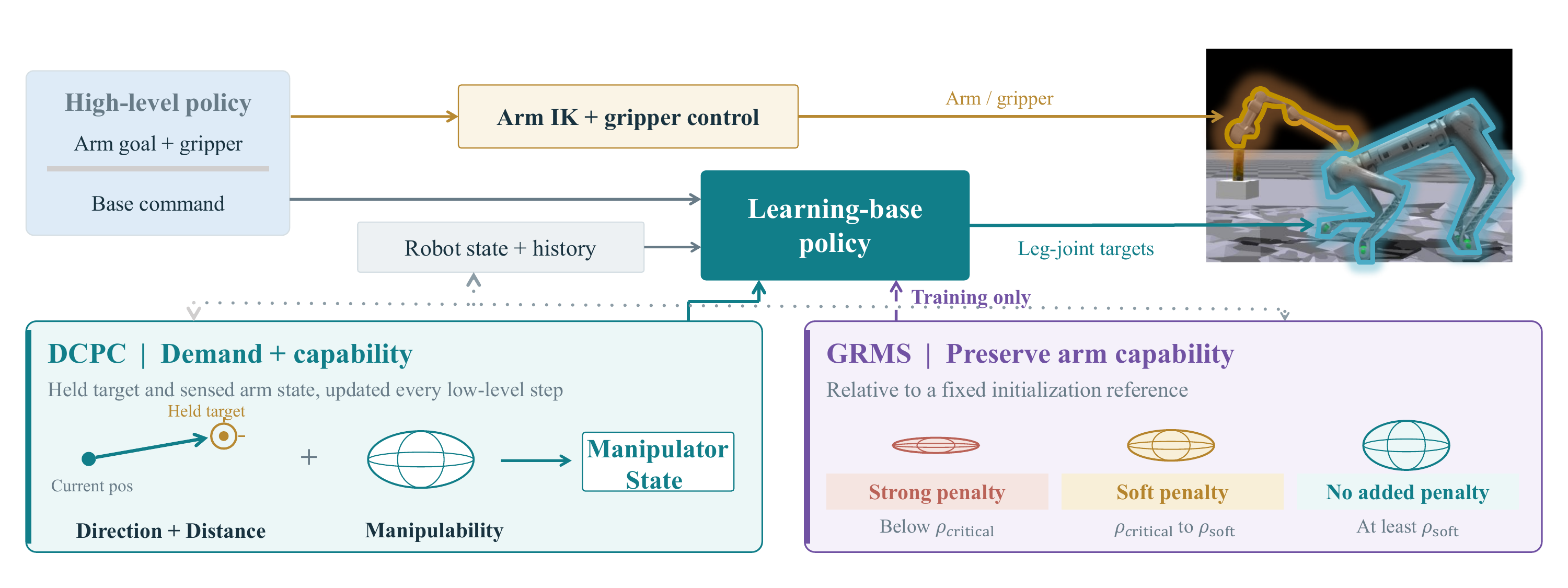}
\caption{Our method within the inherited VBC hierarchy. DCPC (teal) supplies the arm's tracking demand and capability to the base policy; GRMS (purple) shapes learning with a fixed-reference, graded manipulability penalty. Ellipsoids are schematic. Solid, dotted, and dashed arrows denote execution/policy inputs, sensed feedback, and training signals, respectively.}
\label{fig:method_system}
\Description{The inherited high-level policy supplies arm and gripper commands and base commands. A learning-based policy controls the legs. DCPC combines displacement from the current end effector to the held goal with arm manipulability into a five-dimensional input. GRMS uses a fixed initialization reference to apply strong, soft, or no added penalty in three relative-capability regions. Capability ellipsoids are schematic. Dotted lines carry sensed feedback and a dashed line carries the training signal.}
\end{figure*}

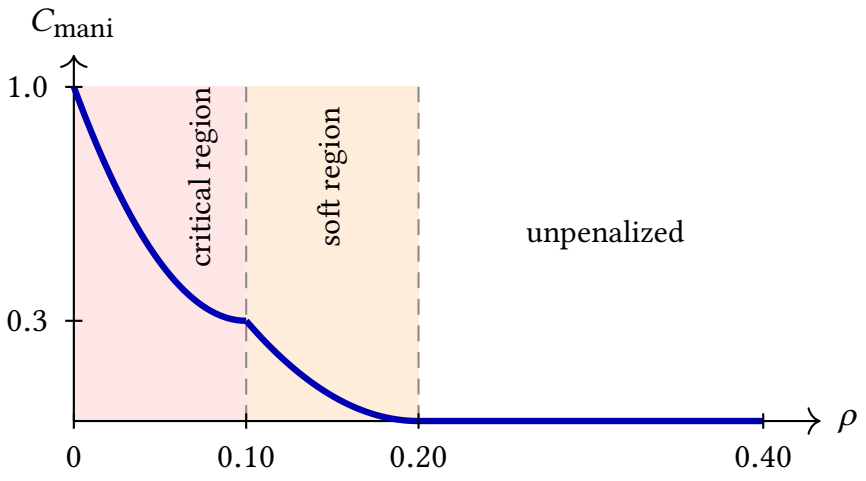
\begin{figure}[t]
\centering
\begin{tikzpicture}[x=0.95cm,y=0.85cm,font=\scriptsize]
\fill[red!10] (0,0) rectangle (1.2,2.6);
\fill[orange!14] (1.2,0) rectangle (2.4,2.6);
\draw[->] (0,0) -- (5.2,0) node[right] {$\rho$};
\draw[->] (0,0) -- (0,2.85) node[above] {$C_{\mathrm{mani}}$};
\draw[densely dashed,black!45] (1.2,0) -- (1.2,2.6);
\draw[densely dashed,black!45] (2.4,0) -- (2.4,2.6);
\draw[very thick,blue!70!black] plot[domain=0:0.1,samples=40] ({12*\x},{2.6*(0.3+0.7*((0.10-\x)/0.10)^2)});
\draw[very thick,blue!70!black] plot[domain=0.1:0.2,samples=40] ({12*\x},{2.6*0.3*((0.20-\x)/0.10)^2});
\draw[very thick,blue!70!black] (2.4,0) -- (4.8,0);
\foreach \x/\lab in {0/0,1.2/0.10,2.4/0.20,4.8/0.40}
 {\draw (\x,-.06)--(\x,.06);\node[below] at (\x,-.06){$\lab$};}
\foreach \y/\lab in {.78/0.3,2.6/1.0}
 {\draw (-.06,\y)--(.06,\y);\node[left] at (-.06,\y){$\lab$};}
\node[rotate=90] at (.9,1.9) {critical region};
\node[rotate=90] at (1.8,1.9) {soft region};
\node at (3.7,1.45) {unpenalized};
\end{tikzpicture}
\caption{GRMS two-threshold relative-manipulability cost with the default values $\rho_{\mathrm{critical}}=0.10$, $\rho_{\mathrm{soft}}=0.20$, and $\kappa=0.3$. The plot magnifies $\rho\in[0,0.4]$; the cost remains zero for $\rho\geq\rho_{\mathrm{soft}}$.}
\label{fig:mani_cost}
\Description{Plot of the GRMS two-threshold relative-manipulability cost with default values: zero above relative score 0.20, a soft penalty between 0.10 and 0.20, and a stronger penalty below 0.10.}
\end{figure}

\section{Problem Formulation}
\label{sec:problem}

We consider a quadrupedal mobile manipulator, composed of a floating-base quadruped, a robotic arm, and a gripper, that is controlled through a hierarchy. Each command specifies the desired end-effector motion, base motion, and gripper state. Inherited controllers execute the arm and gripper commands, and a learning-based policy drives the quadruped through leg-joint targets. Following VBC~\cite{liu2025visual}, the base policy is trained under randomly sampled commands and then frozen; at deployment, a task-specific high-level policy issues the commands.

Let \(t\) denote a low-level control step and \(k(t)\) the most recent command update, whose command is \(\mathbf{c}_{k(t)}\). The base policy produces
\begin{equation}
    \mathbf{a}^{\mathrm{leg}}_t
    =
    \pi_{\theta}
    \left(
        \mathcal{H}_t,
        \mathbf{c}_{k(t)}
    \right),
    \qquad
    \mathbf{a}^{\mathrm{leg}}_t \in \mathbb{R}^{12},
    \label{eq:base_policy}
\end{equation}
where \(\mathcal{H}_t = (\mathbf{o}_{t-H+1},\ldots,\mathbf{o}_t)\) is a history of observable robot states and control commands, and \(\theta\) denotes the learnable parameters.

Although the base and the arm are commanded through separate interfaces, their executions are coupled. Base motion changes where the end-effector goal lies relative to the arm, and thus the arm's remaining motion demand and the configurations it passes through. Arm motion, in turn, changes the whole-body configuration and may require compensatory base motion. A base policy that only tracks its own motion command therefore does not necessarily support the arm.

We formulate base-policy learning as a finite-horizon, goal-conditioned partially observable Markov decision process
\begin{equation}
    \mathcal{M}
    =
    \left(
        \mathcal{S},
        \mathcal{O},
        \mathcal{A},
        \mathcal{P},
        \mathcal{R},
        \gamma,
        T
    \right),
    \label{eq:pomdp}
\end{equation}
where \(\mathcal{S}\) and \(\mathcal{O}\) are the state and observation spaces, \(\mathcal{A}\) is the leg-action space, \(\mathcal{P}\) describes the system dynamics, \(\mathcal{R}\) is the low-level reward, \(\gamma\) is the discount factor, and \(T\) is the horizon. An episode condition \(\boldsymbol{\xi}\sim\mathcal{D}\) specifies the initial robot configuration, the sampled commands, and environment parameters. Together with the IK arm controller and the gripper controller, \(\pi_{\theta}\) induces a trajectory distribution \(p_{\theta}(\tau\mid\boldsymbol{\xi})\), and the policy is optimized as
\begin{equation}
    \theta^{\star}
    =
    \arg\max_{\theta}
    \;
    \mathbb{E}_{\substack{
        \boldsymbol{\xi}\sim\mathcal{D},\\
        \tau\sim p_{\theta}(\cdot\mid\boldsymbol{\xi})
    }}
    \left[
        \sum_{t=0}^{T-1}
        \gamma^{t}
        r_t
    \right].
    \label{eq:optimization_objective}
\end{equation}
For a downstream task with success indicator \(G(\tau)\in\{0,1\}\), such as completing a grasp, task-level performance under a high-level policy is measured by
\begin{equation}
    P_{\mathrm{succ}}(\theta)
    =
    \mathbb{E}_{\substack{
        \boldsymbol{\xi}'\sim\mathcal{D}_{\mathrm{task}},\\
        \tau\sim p^{\mathrm{hi}}_{\theta}(\cdot\mid\boldsymbol{\xi}')
    }}
    \left[
        G(\tau)
    \right],
    \label{eq:grasp_success_objective}
\end{equation}
where \(\mathcal{D}_{\mathrm{task}}\) describes task episodes and \(p^{\mathrm{hi}}_{\theta}\) includes the high-level policy in the loop. Because the downstream task is not part of base-policy training and \(G\) is sparse, \(P_{\mathrm{succ}}\) is not optimized directly. The central design question is therefore which information to supply to \(\pi_\theta\) and how to construct \(r_t\) so that maximizing Eq.~\eqref{eq:optimization_objective} yields a base policy that coordinates with the arm, improving both command tracking and \(P_{\mathrm{succ}}\). Section~\ref{sec:method} gives our answer.

\section{Method}
\label{sec:method}
\subsection{Overview and Kinematic Motivation}
As shown in Figure~\ref{fig:method_system}, our method adds DCPC to the base observation and GRMS to its reward, retaining the high-level architecture, training procedure, and control interface. Each command specifies an end-effector pose goal, forward base velocity, yaw rate, and gripper state, and an IK controller moves the six-degree-of-freedom arm. The hierarchy, command sampling, and low-level execution interfaces follow VBC; high-level teacher training and student distillation follow DQ-Net for each corresponding base policy.

To make the coupling in Section~\ref{sec:problem} concrete, we write the world-frame end-effector velocity as
\begin{equation}
\dot{\mathbf p}^{ee}=\mathbf J_b^p\boldsymbol\nu_b
                     +\mathbf J_a^p\dot{\mathbf q},
\label{eq:coupling}
\end{equation}
where $\boldsymbol\nu_b$ is the base twist, $\mathbf q$ contains the arm joint angles, and $\mathbf J_b^p$ and $\mathbf J_a^p$ are the corresponding translational Jacobian blocks. Equation~\eqref{eq:coupling} suggests two ways in which the base can help. First, the term $\mathbf J_b^p\boldsymbol\nu_b$ can supply part of the required end-effector velocity, which reduces the velocity demand on the arm joints. Second, although base motion does not change an arm-only manipulability measure at fixed $\mathbf q$, it changes the joint motion $\dot{\mathbf q}$ that the IK controller needs, and therefore the configurations the arm visits. Information about the arm's remaining demand and current capability can help the base exploit these effects. DCPC provides this information, and GRMS provides the incentive to use it.

Let $\mathbf p^g_{k(t)}$ denote the end-effector position goal of the current command, expressed in the same world frame as the measured end-effector position $\mathbf p^{ee}_t$. When a high-level policy issues pose increments, as in DQ-Net, each increment is converted into such a goal and held until the next update.

\subsection{Demand--Capability Policy Conditioning}
The base should distinguish a large remaining arm displacement from a nearly completed command, and a well-conditioned arm configuration from one with reduced motion capability. DCPC encodes both distinctions in an arm-to-base signal:
\begin{equation}
\begin{aligned}
\Delta\mathbf p^{ee}_t&=\mathbf p^g_{k(t)}-\mathbf p^{ee}_t,\qquad
A^{ee}_t=\|\Delta\mathbf p^{ee}_t\|_2,\\
\mathbf m^{a\rightarrow b}_t&=
\left[(\Delta\mathbf p^{ee}_t)^\top,A^{ee}_t,\eta_t\right]^\top
\in\mathbb R^5,
\end{aligned}
\label{eq:message}
\end{equation}
where $\eta_t$ is the arm manipulability defined in Eq.~\eqref{eq:manipulability}. The displacement is the residual to the current goal and is recomputed at every low-level step, so it reflects progress made by both the base and the arm. Its Cartesian components preserve metric scale and direction. Including the norm gives the policy direct access to demand magnitude. Manipulability complements task demand with a scalar description of current arm capability.

Let $\mathbf o_t^{\mathrm{VBC}}$ denote the inherited base observation, which contains base and joint states, commands, contact information, and the previous action. The augmented observation and policy are
\begin{equation}
\begin{aligned}
\widetilde{\mathbf o}_t&=
 [ (\mathbf o_t^{\mathrm{VBC}})^\top,(\mathbf m^{a\rightarrow b}_t)^\top]^\top,\\
\mathbf a_t^{\mathrm{leg}}&=\pi_\theta
 (\widetilde{\mathbf o}_{t-H+1:t}).
\end{aligned}
\label{eq:policy}
\end{equation}
Including $\mathbf m^{a\rightarrow b}$ in the history of length $H$ lets the policy relate changes in arm demand to its own recent responses.

\begin{table*}[!t]
\captionsetup{type=table}
\centering
\sbox0{%
\begin{minipage}[b]{0.70\textwidth}
\centering
\small
\setlength{\tabcolsep}{3pt}
\renewcommand{\arraystretch}{1.15}
\textbf{Panel A: Command and end-effector tracking}\\[2pt]
\begin{tabular*}{\linewidth}{@{\extracolsep{\fill}}lcccccc@{}}
\toprule
Method & $v_x$ [m/s] $\downarrow$ & $\omega_z$ [rad/s] $\downarrow$ & $l$ [m] $\downarrow$ & $p$ [rad] $\downarrow$ & $y$ [rad] $\downarrow$ & $D$ [m] $\downarrow$ \\
\midrule
VBC low-level policy & 0.1307 & 0.2178 & 0.0276 & 0.1673 & 0.0991 & 0.1293 \\
RoboDuet & 0.0970 & 0.6059 & \textbf{0.0191} & 0.1809 & 0.0722 & 0.1075 \\
Ours w/o DCPC & 0.1098 & 0.0857 & 0.0226 & \textbf{0.0763} & 0.0733 & \textbf{0.0719} \\
Ours w/o GRMS & \textbf{0.0581} & \textbf{0.0635} & \underline{0.0197} & 0.0988 & \textbf{0.0616} & 0.0794 \\
Ours & \underline{0.0725} & \underline{0.0714} & 0.0218 & \underline{0.0877} & \underline{0.0637} & \underline{0.0757} \\
\bottomrule
\end{tabular*}

\vspace{4pt}
\textbf{Panel B: Body/orientation tracking and survival}\\[2pt]
\begin{tabular*}{\linewidth}{@{\extracolsep{\fill}}lccccc@{}}
\toprule
Method & $\alpha$ [rad] $\downarrow$ & $\beta$ [rad] $\downarrow$ & $\gamma$ [rad] $\downarrow$ & $\zeta$ [rad] $\downarrow$ & Survival $\uparrow$ \\
\midrule
VBC low-level policy & 0.3655 & 0.2629 & 0.2507 & 0.4047 & 0.9135 \\
RoboDuet & 0.3989 & 0.4758 & 0.3901 & 0.4753 & \textbf{0.9996} \\
Ours w/o DCPC & 0.2231 & \textbf{0.1557} & \underline{0.1429} & \underline{0.2530} & 0.9625 \\
Ours w/o GRMS & \textbf{0.1914} & 0.1801 & \textbf{0.1249} & 0.2532 & 0.9830 \\
Ours & \underline{0.2126} & \underline{0.1703} & 0.1545 & \textbf{0.2507} & \underline{0.9980}\\
\bottomrule
\end{tabular*}
\end{minipage}%
}
\begin{minipage}[t]{0.70\textwidth}
\vspace{0pt}
\captionsetup{width=\linewidth,singlelinecheck=false}
\caption{Low-level coordination comparison and ablation. Bold/underlined: best/second-best.}
\label{tab:low_level}
\centering
\usebox0
\end{minipage}\hfill
\begin{minipage}[t]{0.29\textwidth}
\vspace{0pt}
\centering
\captionsetup{type=figure}
\includegraphics[height=\dimexpr\ht0+\dp0\relax,width=\linewidth,keepaspectratio]{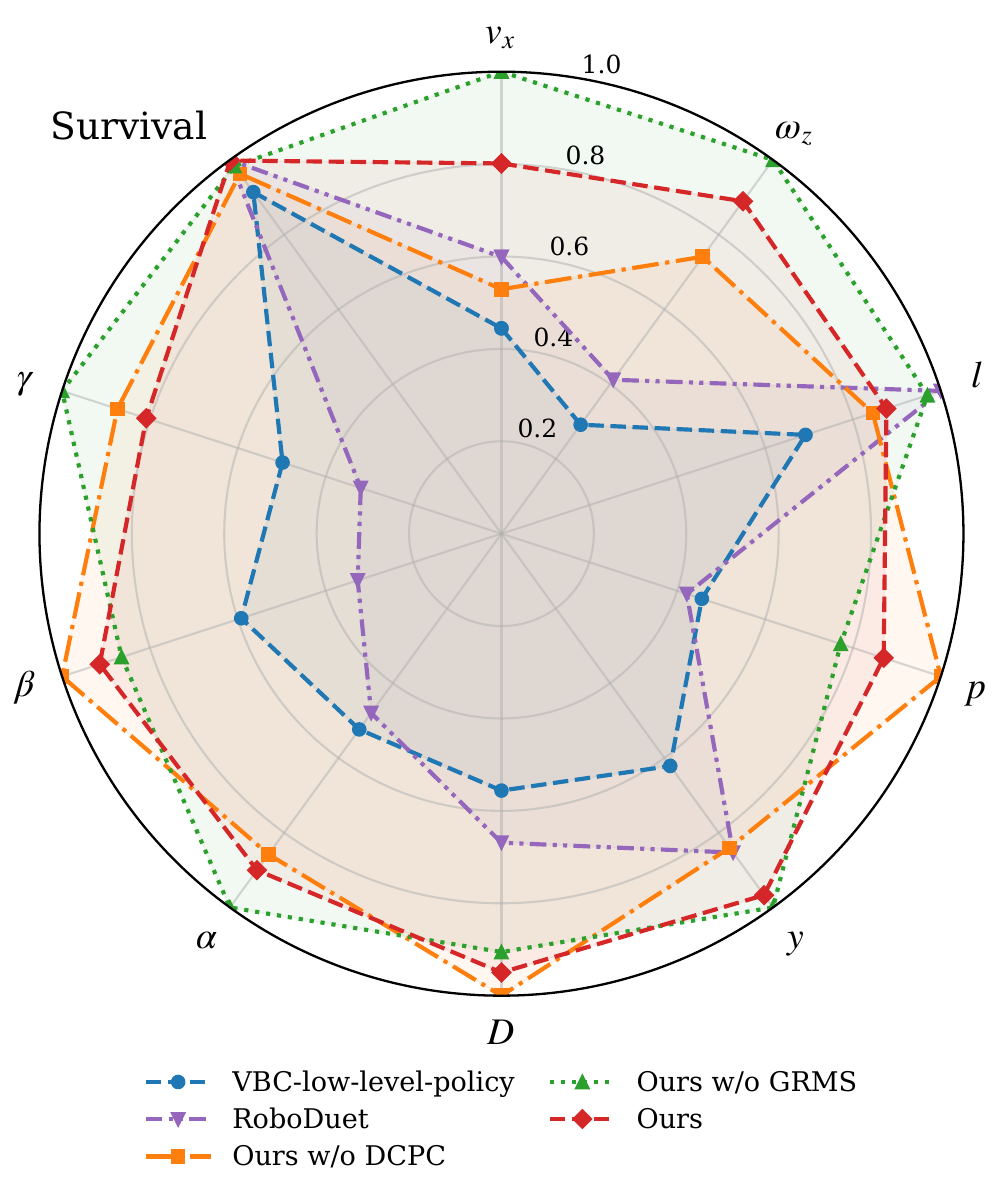}
\caption{Normalized metrics (higher is better).}
\label{fig:capability_radar}
\Description{Radar comparison of five low-level methods on selected tracking errors and survival rate, normalized to the best recorded value for each metric.}
\end{minipage}
\end{table*}

\subsection{Graded Relative Manipulability Shaping}
DCPC makes an unfavorable arm state observable, but it does not reward the base for avoiding that state. GRMS supplies this incentive. For the arm geometric Jacobian $\mathbf J_t\in\mathbb R^{6\times6}$ with singular values $\sigma_{t,i}$, we use a regularized Yoshikawa measure~\cite{yoshikawa1985manipulability}:
\begin{equation}
\eta_t=\prod_{i=1}^{6}\max(\sigma_{t,i},\epsilon),\qquad
\ell_t=\sum_{i=1}^{6}\log\max(\sigma_{t,i},\epsilon),
\label{eq:manipulability}
\end{equation}
with $\epsilon=10^{-6}$. Without regularization, $\eta_t=\sqrt{\det(\mathbf J_t\mathbf J_t^\top)}$, the volume of the manipulability ellipsoid.

Raw manipulability depends on the arm model and Jacobian scaling, so GRMS uses a relative score. We normalize against the median initial log-manipulability across the $B$ parallel environments:
\begin{equation}
\begin{aligned}
\ell_{\mathrm{ref}}&=\operatorname*{median}_{b=1,\ldots,B}\ell_0^{(b)},\\
\rho_t&=\exp\!\left[\operatorname{clip}
 (\ell_t-\ell_{\mathrm{ref}},-20,0)\right].
\end{aligned}
\label{eq:normalization}
\end{equation}
The reference is computed once at initialization and then held fixed, so configurations that deteriorate during training cannot lower their own reference. Evaluating in the log domain keeps the product numerically stable, and $\rho_t$ approximates $\min(\eta_t/\eta_{\mathrm{ref}},1)$ with $\eta_{\mathrm{ref}}=\exp(\ell_{\mathrm{ref}})$.

Maximizing manipulability everywhere would compete with the task objective. GRMS therefore penalizes only two low-capability regions:
\begin{equation}
 C_{\mathrm{mani}}(\rho)=
 \begin{cases}
 0, & \rho\geq\rho_{\mathrm{soft}},\\
 \kappa\left(\dfrac{\rho_{\mathrm{soft}}-\rho}{\rho_{\mathrm{soft}}-\rho_{\mathrm{critical}}}\right)^2,
      & \rho_{\mathrm{critical}}\leq\rho<\rho_{\mathrm{soft}},\\
 \kappa+(1-\kappa)\left(\dfrac{\rho_{\mathrm{critical}}-\rho}{\rho_{\mathrm{critical}}}\right)^2,
      & \rho<\rho_{\mathrm{critical}}.
 \end{cases}
\label{eq:mani_cost}
\end{equation}
Here $\rho_{\mathrm{critical}}<\rho_{\mathrm{soft}}$ are the critical and soft thresholds, and $\kappa\in(0,1)$ is the cost at $\rho=\rho_{\mathrm{critical}}$, where the two branches meet. The soft region provides an early, gentle gradient before the critical region is reached. The critical branch is steeper and extends the cost continuously to one at $\rho=0$. Above $\rho_{\mathrm{soft}}$, the original task objectives dominate. These thresholds define reward regions rather than universal singularity boundaries. Figure~\ref{fig:mani_cost} illustrates the resulting cost.

\subsection{Policy Learning}
For the objective in Eq.~\eqref{eq:optimization_objective}, we augment the inherited locomotion and tracking rewards as
\begin{equation}
r_t=r_t^{\mathrm{VBC}}-\lambda_{\mathrm{mani}}\,C_{\mathrm{mani}}(\rho_t),
\label{eq:reward}
\end{equation}
where $\lambda_{\mathrm{mani}}>0$ weights the GRMS cost before the common global reward scaling. Unless otherwise stated, we use $H=10$, $\rho_{\mathrm{critical}}=0.10$, $\rho_{\mathrm{soft}}=0.20$, $\kappa=0.3$, and $\lambda_{\mathrm{mani}}=0.15$. At deployment, the DCPC signal is computed from sensed joint states and the current goal, and GRMS is not used.

\section{Simulation Experiments}
\label{sec:simulation}

We evaluate the central insight that arm-state feedback and a reward for preserving arm capability jointly improve base assistance. The experiments address three questions: \textbf{Q1}, does the informed base improve whole-body command tracking; \textbf{Q2}, do these gains improve downstream grasping when the base policy changes; and \textbf{Q3}, how do DCPC and GRMS contribute? Mechanism diagnostics and design sensitivity further examine the source of the gains.

\subsection{Experimental Setup}

\textbf{Simulation and benchmark.}
We conduct the experiments in Isaac Gym using a Unitree B1 quadruped equipped with a Z1 arm. Physics simulation runs at 200~Hz, while low-level control operates at 50~Hz. Command-tracking experiments use randomly sampled commands without a high-level policy to isolate low-level execution from task planning. Dynamic grasping experiments follow the trajectory types, speed ranges, and difficulty settings of DQ-Bench~\cite{liang2026dqnet}, with high-level commands updated every eight low-level control steps (6.25~Hz). L1 and L2 use fixed linear or arc trajectories with target speeds of 0--0.15~m/s and 0.15--0.30~m/s, respectively. L3 introduces random planar trajectories at 0--0.30~m/s, while L4 additionally incorporates vertical motion.Together, these levels evaluate coordination under increasingly fast and unpredictable target motion. 

\textbf{Comparison methods.}
We compare the VBC low-level policy~\cite{liu2025visual}, RoboDuet~\cite{pan2025roboduet}, Ours w/o DCPC, Ours w/o GRMS, and the full method (Ours). RoboDuet provides arm-policy guidance to its locomotion policy; its results are taken from the original publication, not a local reproduction. Ours w/o DCPC retains manipulability shaping, whereas Ours w/o GRMS retains demand--capability conditioning. All dynamic object grasping experiments involving high-level policies, including mechanism analysis and hardware evaluation, use DQ-Net's high-level architecture, training procedure, and control interface~\cite{liang2026dqnet}. Relative to DQ-Net, we add only the proposed base-policy observations and reward term; all other settings are identical. For each base-policy variant, we freeze the trained base policy, train a corresponding privileged teacher from scratch, and then distill that teacher into a corresponding visual student. The IK arm controller remains unchanged across variants. The variant using the VBC base policy serves as the DQ-Net baseline, while published VBC results on DQ-Bench (VBC-D) are included separately for reference.

\textbf{Metrics.}
Let $\mathcal T$ contain the control steps of all environments after warm-up, with $\langle\cdot\rangle_{\mathcal T}$ denoting their mean. Following RoboDuet~\cite{pan2025roboduet}, we report mean absolute errors $e_s$ for forward velocity $v_x$, yaw rate $\omega_z$, spherical end-effector position coordinates (radius $l$, pitch $p$, and yaw $y$), and orientation angles $\alpha$, $\beta$, and $\gamma$. Cartesian position error $D$ and geodesic orientation error $\zeta$ measure the overall end-effector pose error:
\begin{equation}
\begin{aligned}
e_s&=\bigl\langle|s^{\mathrm{cmd}}_t-s_t|\bigr\rangle_{\mathcal T},\qquad
D=\bigl\langle\|\mathbf p^{\mathrm{cmd}}_t-\mathbf p^{ee}_t\|_2\bigr\rangle_{\mathcal T},\\
\zeta&=\Bigl\langle\arccos\frac{\operatorname{tr}\bigl((\mathbf R^{\mathrm{cmd}}_t)^{\top}\mathbf R^{ee}_t\bigr)-1}{2}\Bigr\rangle_{\mathcal T},
\end{aligned}
\label{eq:tracking_metrics}
\end{equation}
where ``cmd'' denotes commanded values and $\mathbf R$ is an orientation matrix. The survival rate is $F_{\mathrm{surv}}=\langle\mathbf{1}[z_t\geq0.26~\mathrm{m}]\rangle_{\mathcal T}$, where $z_t$ is base height and $\mathbf{1}[\cdot]$ is an indicator. Grasp success rate, $\mathrm{GSR}=M^{-1}\sum_{j=1}^{M}G(\tau_j)$, estimates Eq.~\eqref{eq:grasp_success_objective} over $M$ episodes. A simulation grasp succeeds when the object is lifted more than 0.35~m above its initial height while remaining within 0.2~m of the end effector.

\subsection{Whole-Body Command Tracking (Q1)}

This experiment tests whether the base can support arm execution while maintaining its own motion commands. In Table~\ref{tab:low_level}, Ours improves all eleven metrics over VBC: $D$ falls from 0.1293 to 0.0757~m (41.45\%), while the survival rate rises from 91.35\% to 99.80\%. The reductions in both base-command errors show that better arm tracking accompanies improved locomotion control. Compared with RoboDuet's published values, Ours improves nine metrics, reducing $D$ by 29.58\% and $\zeta$ by 47.25\%. RoboDuet retains the lowest radial-position error and highest survival rate (99.96\%), whereas Ours achieves lower orientation errors in all three axes. Thus, the gain extends across position, orientation, and base motion, with a small survival-rate difference relative to RoboDuet. Figure~\ref{fig:capability_radar} summarizes selected metrics normalized to their best recorded values.

\subsection{Downstream Dynamic Grasping (Q2)}

Command-tracking performance does not directly reflect success in downstream tasks. We therefore evaluate dynamic grasping on DQ-Bench to examine whether improved low-level coordination translates into higher grasping success rates. Table~\ref{tab:dynamic_grasping} shows that Ours raises mean student GSR from 40.68\% to 58.35\% (+17.68\%) and teacher GSR from 77.23\% to 82.83\% (+5.60\%), equally averaged over L1--L4 with gains computed before rounding the means. Ours improves all eight level--policy combinations. Student gains are 21.6\%, 18.8\%, 17.2\%, and 13.1\% at L1--L4, respectively. Even with vertical target motion at L4, student GSR increases from 39.7\% to 52.8\% and teacher GSR from 77.6\% to 80.2\%. These results show that the proposed base-policy design improves not only command tracking but also downstream grasping success, providing more effective whole-body coordination for both privileged and vision-based task policies across all tested motion patterns.
\begin{table}[!t]
\caption{Grasp success rate [\%] on DQ-Bench levels L1-L4. T/S: teacher/student. }
\label{tab:dynamic_grasping}
\centering
\footnotesize
\setlength{\tabcolsep}{5pt}
\begin{tabular}{@{}lcccccccc@{}}
\toprule
Method & L1-T & L1-S & L2-T & L2-S & L3-T & L3-S & L4-T & L4-S \\
\midrule
VBC-D (published) & 57.5 & 28.6 & 57.4 & 29.0 & 48.7 & 19.1 & 42.7 & 16.0 \\
\midrule
DQ-Net & 84.8 & 58.7 & 67.9 & 24.1 & 78.6 & 40.2 & 77.6 & 39.7 \\
Ours w/o DCPC & 70.3 & 58.8 & 52.6 & 23.5 & 64.1 & 42.2 & 63.9 & 39.9 \\
Ours w/o GRMS & 67.7 & 35.5 & 37.2 & 18.7 & 61.8 & 31.9 & 52.4 & 27.9 \\
Ours & \textbf{93.1} & \textbf{80.3} & \textbf{71.8} & \textbf{42.9} & \textbf{86.2} & \textbf{57.4} & \textbf{80.2} & \textbf{52.8} \\
\bottomrule
\end{tabular}
\end{table}

\subsection{Complementarity of DCPC and GRMS (Q3)}

\textbf{Component contributions.}
The two ablations determine whether explicit arm feedback and capability shaping are useful individually and in combination. Their command-tracking results differ: Ours w/o GRMS achieves the lowest base-velocity errors, Ours w/o DCPC the lowest $D$, and the full method the lowest $\zeta$ and highest survival rate among our variants (Table~\ref{tab:low_level}). The full method is not best on every tracking metric; its benefit is the combined tracking, survival, and grasping performance.

\textbf{Task-level complementarity.}
The full method outperforms both ablations at every difficulty level for both teacher and student (Table~\ref{tab:dynamic_grasping}). Removing DCPC lowers mean teacher/student GSR to 62.73\%/41.10\%; removing GRMS lowers them to 54.78\%/28.50\%. Both ablations fall below DQ-Net in teacher GSR at every level. For the student, shaping alone is close to DQ-Net on average (41.10\% versus 40.68\%), while conditioning alone is lower at every level. Thus, neither component alone reproduces the full method's task-level gain. This agrees with Section~\ref{sec:method}: DCPC supplies explicit demand and capability feedback, while GRMS makes preserving that capability part of the base's objective.

\textbf{Tracking and coordination.}
The variant with the best base tracking is the weakest grasper, and the variant with the lowest end-effector position error also trails the full method in GSR. These variants show that lower base or end-effector position errors alone do not imply higher grasping success. Successful grasping requires useful base assistance throughout the interaction, motivating the following analysis of arm capability and base response.

\subsection{Coordination Mechanism Analysis}
\label{sec:coordination_analysis}

\begin{table}[!t]
\caption{Mechanism diagnostics. $C_{\mathrm{crit}}$: critical-region occupancy [\%]; Response: response latency [ms]; No response: no-response rate [\%].}
\label{tab:mechanism_planned}
\centering
\footnotesize
\setlength{\tabcolsep}{2pt}
\begin{tabular}{@{}lccccc@{}}
\toprule
Method & $D\downarrow$ & $C_{\mathrm{crit}}\downarrow$ & $q_{.05}(\sigma_{\min})\uparrow$ & Response $\downarrow$ & No response $\downarrow$ \\
\midrule
VBC low-level policy & 0.0868 & 35.17 & 0.0003 & 384 & 88 \\
Ours w/o DCPC & \textbf{0.0531} & 24.80 & 0.0156 & 360 & 80 \\
Ours w/o GRMS & 0.0773 & 5.07 & 0.0200 & 241 & 86 \\
Ours & 0.0607 & \textbf{0.17} & \textbf{0.0557} & \textbf{180} & \textbf{74} \\

\bottomrule
\end{tabular}
\end{table}

We compare the four base policies, each with its correspondingly retrained high-level teacher and the same IK arm controller. Training budgets and initialization distributions are matched. Evaluation uses 200 paired scenarios per DQ-Bench level, with identical target motion and initial states across methods. For each method, we run 50 paired trials to test whether the base assists the arm during difficult end-effector tracking. In each trial, we apply a horizontal step change to the end-effector target that is difficult for the arm to track, while keeping the commanded base motion fixed.

\textbf{Capability and response metrics.}
Critical-region occupancy, denoted consistently by $C_{\mathrm{crit}}$, is the fraction of an episode spent below the common relative-manipulability threshold:
\begin{equation}
C_{\mathrm{crit}}=\frac{1}{N}\sum_{t=1}^{N}\mathbf{1}[\rho_t<0.10],
\end{equation}

where $N$ is the number of control steps. $C_{\mathrm{crit}}$ is the fraction of control steps for which $\rho_t$ falls below the critical threshold; a lower value indicates less time spent near singular configurations. Evaluation computes $\rho_t$ using a shared reference from a predefined set of Z1 configurations. We also report $D$ in meters and $q_{0.05}(\sigma_{\min})$, the fifth percentile of the smallest Jacobian singular value. A higher $q_{0.05}(\sigma_{\min})$ indicates a larger lower-tail margin from singularity and thus better kinematic robustness. All Jacobian-based quantities use the same Jacobian convention and row scaling. Metrics are computed per episode and averaged equally over L1--L4. 

Before applying the target change, we measure the standard deviation of the base-velocity component along the direction of the end-effector target step. The response threshold is three times this standard deviation. We consider the base to have responded if the change in this velocity component exceeds the threshold for three consecutive control steps. The response onset is the time of the first of those three steps. Response latency is the average onset time, in milliseconds, for trials in which the base responds within 1~s. We report both $C_{\mathrm{crit}}$ and the no-response rate within 1~s as percentages. Table~\ref{tab:mechanism_planned} reports the detailed experimental results.

\textbf{Capability preservation.}
Ours lowers $C_{\mathrm{crit}}$ from VBC's 35.17\% to 0.17\%, increases $q_{0.05}(\sigma_{\min})$ from 0.0003 to 0.0557, and reduces $D$ from 0.0868 to 0.0607~m. DCPC reaches 5.07\% occupancy, whereas GRMS reaches 24.80\%. GRMS achieves the lowest $D$ (0.0531~m), yet the arm spends nearly a quarter of its control steps in the critical region. The full method thus combines the lowest critical-region occupancy and largest lower-tail capability margin among these variants, although it does not minimize $D$.

\textbf{Response to arm demand.}
Ours lowers the no-response rate from VBC's 88\% to 74\%, increasing the response proportion. Among trials responding within 1~s, mean onset falls from 384 to 180~ms; DCPC alone yields 241~ms and GRMS alone 360~ms. Thus, more trials respond and the mean onset is earlier among responding trials, while most trials still show no response within 1~s.

\subsection{Design Sensitivity Analysis}

This experiment examines whether the gains brought by DCPC and GRMS depend on the explicit displacement-magnitude feature or on a particular choice of manipulability thresholds. We compare the default design with variants that change one design choice at a time. The default design uses the complete DCPC input
$[(\Delta\mathbf p^{ee})^\top,A^{ee},\eta]^\top$
and the GRMS threshold pair $(0.10,0.20)$. The ``w/o norm'' variant removes only the displacement magnitude
$A^{ee}=\|\Delta\mathbf p^{ee}\|_2$,
while retaining the Cartesian residual and manipulability, resulting in
$[(\Delta\mathbf p^{ee})^\top,\eta]^\top$.
For the GRMS sensitivity study, we retain the complete DCPC input and vary only the threshold pair in Eq.~\eqref{eq:mani_cost}, while keeping $\kappa$ and $\lambda_{\mathrm{mani}}$ unchanged:
\begin{equation*}
(\rho_{\mathrm{critical}},\rho_{\mathrm{soft}})
\in
\{(0.05,0.10),(0.10,0.20),(0.15,0.30)\}.
\end{equation*}

For each variant, the teacher is retrained and the student distilled for its corresponding base, then evaluated on the same DQ-Bench test scenarios used in the Coordination Mechanism Analysis, with 200 paired scenarios per difficulty level. GSR is averaged equally over L1--L4. $C_{\mathrm{crit}}$ is consistently computed using the fixed evaluation criterion $\rho<0.10$ and the same common reference. The resulting teacher GSR, student GSR, and critical-region occupancy are reported in Table~\ref{tab:design_sensitivity}.

\begin{table}[!htbp]
\caption{Ablation and sensitivity analysis of the DCPC input and GRMS thresholds. GSR and $C_{\mathrm{crit}}$ are percentages.}
\label{tab:design_sensitivity}
\centering
\footnotesize
\setlength{\tabcolsep}{5pt}
\begin{tabular}{@{}lcccc@{}}
\toprule
DCPC input & GRMS thresholds & GSR-T $\uparrow$ & GSR-S $\uparrow$ & $C_{\mathrm{crit}}\downarrow$ \\
\midrule
default & $(0.10,0.20)$ & 82.8 & \textbf{58.4} & \textbf{0.17} \\
w/o norm & $(0.10,0.20)$ & 16.8 & 8.3 & 10.29 \\
default & $(0.05,0.10)$ & \textbf{83.1} & 51.9 & 2.21 \\
default & $(0.15,0.30)$ & 70.7 & 33.8 & 3.33 \\
\bottomrule
\end{tabular}
\end{table}

Removing the displacement magnitude reduces teacher/student GSR from 82.8\%/58.4\% to 16.8\%/8.3\% and increases $C_{\mathrm{crit}}$ from 0.17\% to 10.29\%. Although the magnitude is determined by the Cartesian residual, explicitly providing it improves performance under the current training settings.

Using the lower threshold pair $(0.05,0.10)$ yields the highest teacher GSR of 83.1\%, only 0.3 percentage points above the default, but reduces student GSR from 58.4\% to 51.9\% and increases $C_{\mathrm{crit}}$ from 0.17\% to 2.21\%. Conversely, the higher threshold pair $(0.15,0.30)$ reduces teacher/student GSR to 70.7\%/33.8\% and increases $C_{\mathrm{crit}}$ to 3.33\%. Among the three tested threshold pairs, the default yields the highest student GSR and lowest critical-region occupancy, with teacher GSR within 0.3 percentage points of the best, supporting its overall balance under these settings.

\section{Transfer Experiments}

\subsection{Robot-to-Robot Transfer}
To evaluate the applicability of the proposed method across different robotic platforms, we independently train base policies for B1 and B2, both equipped with the Z1 arm. The two platforms use the same policy architecture, DCPC inputs, GRMS formulation, observation-history length, control frequencies, and stage-wise training budgets, while the dynamics, joint limits, actuator parameters, arm mounting transforms, and camera calibration are configured according to each platform. For each platform's base policy, the high-level teacher is retrained and the student distilled using the same procedures.
\begin{table}[H]
\caption{DQ-Bench grasp success rate [\%] with platform-specific training. T/S: teacher/student.}
\label{tab:robot_comparison}
\centering
\footnotesize
\setlength{\tabcolsep}{5pt}
\begin{tabular}{@{}lcccccccc@{}}
\toprule
robot & L1-T & L1-S & L2-T & L2-S & L3-T & L3-S & L4-T & L4-S \\
\midrule
\texttt{b1z1} & 93.1 & 80.3 & 71.8 & 42.9 & 86.2 & 57.4& 80.2 & 52.8 \\
\texttt{b2z1} & 80.4 & 67.0 & 58.3 & 28.8 & 78.1 & 40.7 & 74.8 & 39.1 \\
\bottomrule
\end{tabular}
\end{table}

As shown in Table~\ref{tab:robot_comparison}, B2 performs worse than B1 across all difficulty levels, with average gaps of 9.93 and 14.45 percentage points for the teacher and student policies, respectively. The student policies on both platforms achieve their lowest GSR at L2, with 42.9\% on B1 and 28.8\% on B2, indicating that faster target motion remains a major challenge for dynamic grasping. Despite the performance differences caused by platform-specific dynamics, the proposed method learns effective base--arm coordination behaviors on both B1 and B2, suggesting that the proposed coordination mechanism is not tied to a single quadrupedal platform. We further deploy the visual student trained on B2 to the real robot below to evaluate its simulation-to-real transfer capability.

\subsection{Simulation-to-Real Transfer}
\label{sec:hardware}

\begin{figure*}[t]
\centering
\begin{minipage}[t]{0.325\textwidth}
\centering
\vspace{0pt}
\includegraphics[width=\linewidth,pagebox=cropbox,clip]{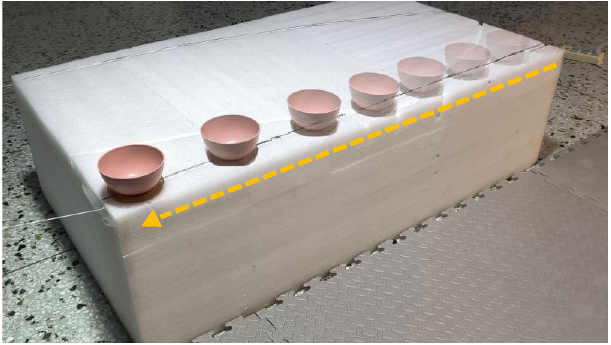}
\par\vspace{2pt}
{\small\bfseries (a) horizontal translation\par}
\end{minipage}\hfill
\begin{minipage}[t]{0.325\textwidth}
\centering
\vspace{0pt}
\includegraphics[width=\linewidth,pagebox=cropbox,clip]{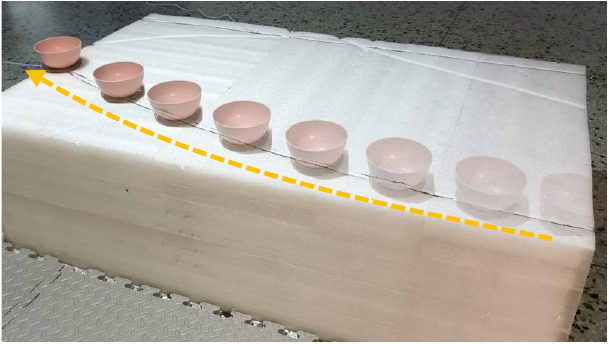}
\par\vspace{2pt}
{\small\bfseries (b) horizontal arc\par}
\end{minipage}\hfill
\begin{minipage}[t]{0.325\textwidth}
\centering
\vspace{0pt}
\includegraphics[width=\linewidth,pagebox=cropbox,clip]{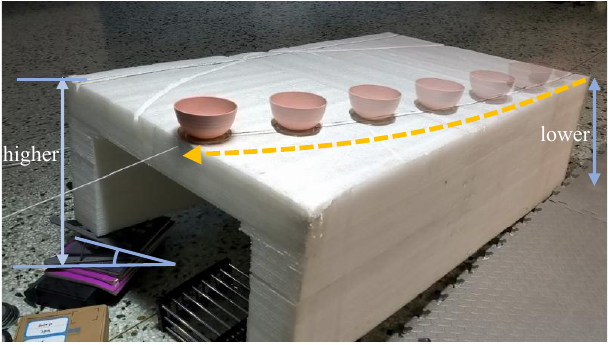}
\par\vspace{2pt}
{\small\bfseries (c) spatial trajectory involving vertical motion\par}
\end{minipage}
\caption{Target-motion trajectories used in the real-world dynamic grasping experiments. Dashed yellow arrows indicate the motion paths.}
\label{fig:real_objects}
\Description{Three side-by-side views show successive target positions along horizontal translation, a horizontal arc, and a short spatial trajectory involving vertical motion. Dashed yellow arrows indicate the paths, and height annotations in the third view indicate the vertical variation.}
\end{figure*}

\begin{figure*}[t]
\centering
\begin{minipage}[t]{0.325\textwidth}
\centering
\vspace{0pt}
\includegraphics[width=\linewidth,pagebox=cropbox,clip]{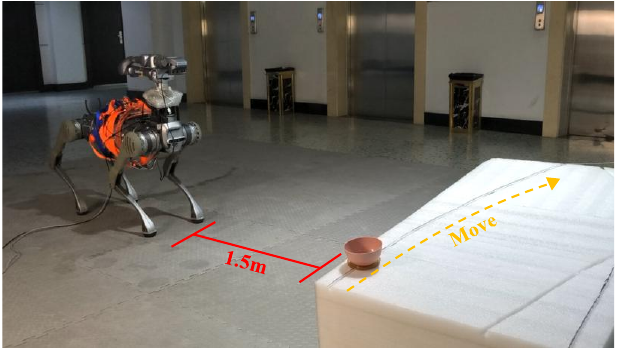}
\par\vspace{2pt}
{\small\bfseries (a) task initializing\par}
\end{minipage}\hfill
\begin{minipage}[t]{0.325\textwidth}
\centering
\vspace{0pt}
\includegraphics[width=\linewidth,pagebox=cropbox,clip]{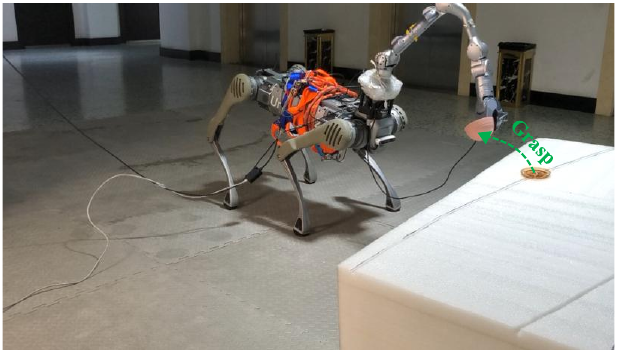}
\par\vspace{2pt}
{\small\bfseries (b) intercepting a moving target\par}
\end{minipage}\hfill
\begin{minipage}[t]{0.325\textwidth}
\centering
\vspace{0pt}
\includegraphics[width=\linewidth,pagebox=cropbox,clip]{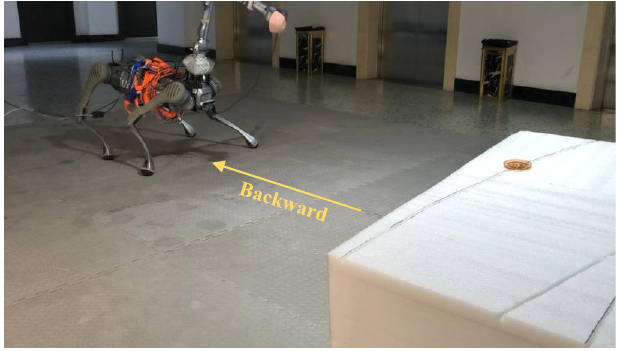}
\par\vspace{2pt}
{\small\bfseries (c) task finishing\par}
\end{minipage}
\caption{Real-robot dynamic grasping sequence: task initialization, interception of a moving target, and task completion.}
\label{fig:real_robot_grasp}
\Description{Three successive views show the quadrupedal mobile manipulator initially separated from a moving bowl, intercepting and grasping the bowl with its arm, and moving backward while holding the bowl.}
\end{figure*}

\textbf{Experimental setup.}The hardware experiments evaluate whether the proposed method can improve dynamic grasping performance under real sensing and actuation. The experimental platform consists of a Unitree B2 quadruped, a Z1 arm, and two Intel RealSense D435i cameras mounted on the body and wrist, respectively. During the experiments, an operator moves the target objects along three pre-marked trajectories: horizontal translation, a horizontal arc, and a spatial trajectory involving vertical motion, as shown in Figure~\ref{fig:real_objects}. A trial is considered successful if the robot lifts the object at least 0.10~m above its release height and maintains a continuous 3~s hold within 10~s of target-motion onset. Object geometry, initial pose, initial separation, and target motion speed are kept consistent between the two methods to minimize differences in task conditions. Each method is evaluated in five trials per trajectory, resulting in 15 trials per method and 30 hardware trials in total.

\begin{table}[!t]
\caption{Hardware grasping: successes/trials and overall GSR. Five trials for each method on each trajectory.}
\label{tab:hardware_main}
\centering
\footnotesize
\setlength{\tabcolsep}{5pt}
\begin{tabular}{@{}lcccc@{}}
\toprule
Method & Translation $\uparrow$ & Arc $\uparrow$ & Spatial $\uparrow$ & Overall $\uparrow$  \\
\midrule
DQ-Net & 3/5  & 3/5  & 2/5  & 8/15 (53.3\%)  \\
Ours & 4/5  & 3/5  & 3/5  & 10/15 (66.7\%) \\
\bottomrule
\end{tabular}
\end{table}

As shown in Table~\ref{tab:hardware_main}, Ours succeeds in 10 of 15 trials, corresponding to a GSR of 66.7\%, whereas DQ-Net succeeds in 8 of 15 trials, corresponding to a GSR of 53.3\%. Ours gains one additional success on both the horizontal translation and spatial trajectories, while the two methods achieve the same result on the arc trajectory. With the same high-level architecture, training procedure, and control interface, and high-level policies trained for their respective bases, Ours improves real-world grasp success from 53.3\% to 66.7\%. An example real-robot grasping sequence is shown in Figure~\ref{fig:real_robot_grasp}. These results indicate that the DCPC and GRMS coordination mechanisms learned in simulation can transfer to the real B2+Z1 platform and retain their performance benefit for dynamic grasping despite real sensing noise, actuation errors, and simulation-to-real dynamics discrepancies.

\FloatBarrier

\section{Conclusion}
We present a method for improving hierarchical quadrupedal loco-manipulation by informing the base policy of the arm’s tracking demand and motion capability. DCPC provides a compact five-dimensional message encoding the remaining end-effector displacement, its magnitude, and arm manipulability, while GRMS introduces a graded penalty for manipulability degradation relative to a fixed reference. Together, these components enable the base to observe the arm’s needs and learn to preserve its motion capability within the existing control hierarchy. Simulation experiments demonstrate improved whole-body command tracking and downstream dynamic grasping, with ablation studies supporting the complementary roles of observation conditioning and reward shaping. Mechanism analysis shows reduced low-manipulability exposure, a higher response proportion, and earlier response onset. Real-world experiments demonstrate that the learned coordination benefits extend to physical hardware. These findings highlight the value of combining explicit arm-state feedback with capability-preserving rewards to improve coordination between locomotion and manipulation. However, the current formulation summarizes arm capability using a scalar manipulability measure, which does not explicitly capture directional differences in motion capability. This motivates exploring direction-aware representations, such as manipulability ellipsoids, to better relate capability feedback to task-specific motion demands. The observed sensitivity to manually specified reward thresholds also calls for a more adaptive approach. Future work will investigate adapting these thresholds to task demands and arm states, aiming to reduce manual tuning and enable capability preservation to more directly support downstream task performance.

\bibliographystyle{ACM-Reference-Format}
\bibliography{references}

\end{document}